\documentclass[11pt]{article}
\usepackage[margin=1.08in,letterpaper]{geometry}
\usepackage{amsmath,amsthm,amssymb,mathtools}
\usepackage{xcolor}
\definecolor{navy}{RGB}{15,58,92}
\usepackage[colorlinks=true,linkcolor=navy,citecolor=navy,urlcolor=navy]{hyperref}
\hypersetup{pdftitle={A Lower Bound of Order H\string^2 S sqrt(K)/epsilon on Minimax Regret in Locally Private Tabular Reinforcement Learning - A Negative Answer to Richard's Main Open Question},pdfauthor={Kaiyue Yang}}
\newtheorem{theorem}{Theorem}
\newtheorem{lemma}[theorem]{Lemma}
\newcommand{\E}{\mathbb{E}}
\newcommand{\av}{\operatorname{av}}

\newcommand{\eps}{\varepsilon}
\newcommand{\Reg}{\mathcal R}
\newcommand{\KL}{D_{\rm KL}}
\newcommand{\TV}{\operatorname{TV}}
\newcommand{\ind}{\mathbf 1}

\newcommand{\arx}[1]{\mbox{\href{https://arxiv.org/abs/#1}{arXiv:#1}}}
\title{\vspace{-2.5em}\bfseries\Large
A Lower Bound of Order $H^2 S\sqrt{K}/\varepsilon$ on Minimax Regret in\\[2pt]
Locally Private Tabular Reinforcement Learning\\[6pt]
\normalfont\large\itshape A Negative Answer to Richard's Main Open Question}
\author{Kaiyue Yang\\[2pt]
  \small\href{mailto:yangky24@mails.tsinghua.edu.cn}{\texttt{yangky24@mails.tsinghua.edu.cn}}}
\date{}
\begin{document}
\maketitle
\vspace{-2.5em}
\begin{abstract}
Richard (2026, Section 6) asks whether the lower bound in his
Corollary 1 is tight for locally private tabular reinforcement learning.
We give a negative answer. With two actions, we prove a minimax regret
lower bound of order $H^2 S\sqrt{K}/\varepsilon$, improving the bound
from the contextual bandit reduction by a factor of $H$. Here $H$ is
the horizon, $S$ the number of states and $K$ the number of episodes.
The result holds for $0<\varepsilon\le1$, $H\ge256$, $S\ge CH^4$ and
$K\ge CS^2H^{10}/\varepsilon^2$ when all users report their trajectories
through the same locally private channel fixed before play.
In our construction, a user who reaches a decision state $i$ stages
earlier waits $i$ stages longer after leaving it. The resulting shift
allows different arrival times to single out different components of
the same time-homogeneous transition law.
\end{abstract}

\section{Introduction}
How much larger can minimax regret be in tabular reinforcement learning
than in contextual bandits under local differential privacy? Richard
\cite[Corollary 1]{Richard} obtains a factor of $H$ by letting the first
action determine the law of the rewards over the remaining $H-1$ stages. In
Section~6 he writes, \textquotedblleft The main open question is whether
the lower bound of Corollary 1 is tight.\textquotedblright{}
We show that the ratio of the two minimax regrets can grow at least
as fast as $H^2$, even with two actions.

Let $\Reg^\star$ denote the minimax expected regret over $K$ episodes
with $S$ states, $A$ actions, horizon $H$ and privacy parameter $\eps$.
For $S\ge4$, $A,H\ge2$ and $0<\eps\le1$, Corollary 1 and Theorem 3 of
Richard~\cite{Richard} give
\begin{equation}\label{known}
 H\min\{K,S\sqrt{AK}/\eps\}\lesssim\Reg^\star
 \le\widetilde O\big(H^2 S^2(\sqrt{AK}+A)/\eps\big).
\end{equation}
In the reduction, the learner need only identify one action at each
initial state. In a finite-horizon problem the same state can call for
different actions at different stages. We prescribe the better action independently at each of $m$ possible
arrival times, with $m$ proportional to $H$. The difficulty is to ensure
that a private message about one visit reveals little about the choices
at other arrival times.

\begin{theorem}\label{main}
Let $A=2$, $H\ge256$ and $0<\eps\le1$. For some absolute constants $c,C>0$,
\[
 S\ge CH^4,\qquad K\ge CS^2H^{10}/\eps^2
 \quad\Longrightarrow\quad
 \Reg^\star\ge cH^2S\sqrt K/\eps .
\]
The lower bound holds with deterministic rewards and a fixed initial state.
\end{theorem}

To see the separation, set $\eps=1$ and take $S\asymp H^4$ and
$K\asymp H^{18}$ with sufficiently large constants. The lower bound in
\eqref{known} is then of order $H^{14}$, whereas Theorem~\ref{main}
gives $H^{15}$. No fixed power of $\log(HSAK)$ accounts for the difference.
On this sequence the contextual bandit minimax regret is of order
$S\sqrt K\asymp H^{13}$ by Theorems 1 and 2 of Richard~\cite{Richard}.
The exact minimax rate for general $S,A,H,K$ remains open.

\section{The model and the construction}

Garcelon et al.~\cite{Garcelon} study regret under local differential
privacy in episodic reinforcement learning. We use the model of Richard \cite[Section 3]{Richard}. The transition and
reward laws are time-homogeneous and unknown, and rewards take values in
$[0,1]$. Initial distributions may vary across episodes. Before the first
episode the learner chooses a channel $Q$ satisfying
\[
 Q(E\mid\tau)\le e^\eps Q(E\mid\tau')
\]
for all trajectories $\tau,\tau'$ and measurable sets $E$. In episode $k$
the learner chooses a Markov policy $\pi_k$ using its own randomization
and the preceding messages. A new user follows this policy and reports
one draw from $Q(\cdot\mid\tau_k)$ using fresh randomness. The input is
the trajectory $(S_1,A_1,R_1,\ldots,S_H,A_H,R_H,S_{H+1})$.
In particular, the channel has no access to the actions prescribed at
unvisited states.

Write $V^\pi(s)$ for the expected total reward under $\pi$ starting from
$s$, and $V^*(s)=\max_\pi V^\pi(s)$. For a fixed start $s_0$ the regret is
$\Reg_K=\sum_{k=1}^K(V^*-V^{\pi_k})(s_0)$. We take the infimum over
learners and channels of the worst-case expected regret.

As in Domingues et al.~\cite{Domingues}, we allow the same state to be
reached at several stages. Here all arrivals share one transition law.
We arrange for a user arriving earlier to wait longer after leaving that
state. The waiting time determines which of several entries of a fixed
sign sequence is used in the next random transition.

\subsection{Arrival and stopping times}

Put
\[
 m=\lfloor H/16\rfloor,\quad r=\lfloor S/4\rfloor,\quad
 n=4m,\quad b=1/(32m),\quad D=64m^4 .
\]
There are $r$ decision states $x=1,\ldots,r$. At each of these states
the user chooses between actions $a=+1$ and $a=-1$.
From $s_0$ at stage 1, the process selects $i$ uniformly from
$\{0,\ldots,m-1\}$. A chain of $h_i-2$ states leads to a uniformly chosen
decision state at stage
\[
                         h_i=H-n-1-i .
\]
At $s_0$ and on the delay chains, the actions have identical transitions.
Action $+1$ pays $1/2$ and action $-1$ pays zero.

At $x$, either action pays $1/2$ and leads to a state $y=(s,t)$,
$s=\pm1$, $1\le t\le D$, with probability $P_{xa}(s,t)$ defined below.
At $(s,t)$ the user can wait or stop. Waiting advances $t$ by one,
leaving $s$ unchanged. Stopping selects a sign $\sigma$ with probability
\[
                 \Pr(\sigma\mid s,t)=\tfrac12+\sigma b s g_t,
                  \qquad \sigma=\pm1 ,
\]
and leads to one of two reward chains according to $\sigma$.
The signs $g_1,\ldots,g_{D+H}$ are fixed throughout the experiment. Waiting ($+1$) and stopping
($-1$) both pay $1/2$. We leave the counter at $D+H$ on any further wait.

On chain $\sigma$ the actions again have identical transitions. Action $-1$
pays zero and action $+1$ pays, at step $v$,
\[
 \frac12+\frac{\sigma}{8}
    +\frac14\big(\ind\{v=n\}-\ind\{v=n+1\}\big).
\]
After step $n+1$, the chain stays in a state with the rewards of step 1.
The extra $1/4$ at step $n$ is retained precisely when the episode ends
at that step. 

If the user waits $j$ times and then stops, there are
$q=n+i-j$ stages left. With all chain rewards collected, the expected
gain over a constant reward of $1/2$ after leaving $x$ is
\begin{equation}\label{stop}
        \frac14\ind\{j=i\}+\frac{bq}{4}s g_{t+j},
                  \qquad 0\le j\le n+i .
\end{equation}
Since $\E[\sigma\mid s,t,j]=2bs g_{t+j}$ and $q<5m$, the second term
has absolute value less than $5mb/4<1/16$. Never stopping gives zero
gain. Thus waiting exactly $i$ times is better by at least $1/8$ than
any other choice.
A user who arrives $i$ stages earlier waits $i$ stages longer. In each
case the optimal stopping stage is $h_i+1+i=H-n$, so this rule is Markov.

\subsection{The transition probabilities}

For each $x$ fix $m$ signs $\xi_{x0},\ldots,\xi_{x,m-1}$. We want
$\xi_{xi}$ to be the better action at $x$ at stage $h_i$.
By \eqref{stop}, the only part of
the continuation value that depends on $(s,t)$ is proportional to
$w_i(s,t)=s g_{t+i}$. For $0<\delta\le1/(2m)$ take
\begin{equation}\label{kernel}
 P_{xa}(s,t)=\frac1{2D}\left(1+a\delta s
              \sum_{j=0}^{m-1}\xi_{xj}g_{t+j}\right).
\end{equation}
Summing over $s$ gives $1/D$, and each probability is at least $1/(4D)$.
Put
\[
 \rho_{ij}=\frac1D\sum_{t=1}^D g_{t+i}g_{t+j},\qquad
 L(g)=\sum_{i\ne j}|\rho_{ij}|.
\]
Since $\rho_{ii}=1$,
\begin{equation}\label{mean}
 \E_{P_{xa}}[s g_{t+i}]
 = a\delta\left(\xi_{xi}+\sum_{j\ne i}\rho_{ij}\xi_{xj}\right).
\end{equation}
By \eqref{stop}, the expected gain from action $a$ followed by optimal play is
\[
             \frac14+\frac{bn}{4}\E_{P_{xa}}[w_i(s,t)] .
\]
If $L(g)\le1/2$, the term in parentheses in \eqref{mean} has sign
$\xi_{xi}$ and absolute value at least $1/2$. The two expectations of
$w_i$ then differ by at least $\delta$. Thus $\xi_{xi}$ is the better
action, with a gap of at least $bn\delta/4$.

The construction uses $r+2(D+H)+O(mH+n)\le S$ states under the
assumption on $S$. Unreachable states may be added. All rewards are
deterministic, and the transition probabilities do not depend on the stage.

\section{Choice of the signs}

Although the decision at $h_i$ depends only on $\xi_{xi}$, the
transition in \eqref{kernel} depends on the entire row of signs at $x$.
A message about this transition might therefore help the learner at
several other arrival times. We choose $g$ to limit how much the learner
can gain in this way.

Write $\av$ for the uniform average over the indicated indices.
We shall use the following elementary bound twice.

\begin{lemma}\label{shift}
Let $g_1,\ldots,g_{D+H}$ be independent fair signs. For each $t$ let
$F_t(1),F_t(-1)$ be fixed vectors of norm at most one in a real Hilbert
space, with $\|F_t(1)-F_t(-1)\|\le2d$. For $0\le i,j<m$,
\[
 \E_g\left\|\frac1D\sum_{t=1}^D g_{t+j}F_t(g_{t+i})\right\|^2
 \le \frac1D+d^2\ind\{i=j\}.
\]
\end{lemma}
\begin{proof}
The diagonal terms in the square contribute at most $1/D$. Consider
$t<t'$. For $j<i$, the leftmost sign $g_{t+j}$ occurs only as a multiplier
in the first summand. For $j>i$, the rightmost sign $g_{t'+j}$ plays the
same role in the second. Averaging that sign makes the cross term zero.
For $j=i$, the two summands are independent. The mean of the summand
at $t$ is $\{F_t(1)-F_t(-1)\}/2$, so each cross term is at most $d^2$
in expectation.
\end{proof}

Taking $F_t(v)=v$ gives $\E_g|\rho_{ij}|\le D^{-1/2}$ for $i\ne j$.
Consequently $\E_g L(g)\le m^2/\sqrt D=1/8$.

For the second application, fix the channel $Q$. As in
\cite{ACT}, we compare the output densities relative to a common measure.
Let $\mu$ be the law of the message at one fixed input independent of $g$.
Put
\[
 f_\tau=\frac{1}{2\eps}\left(\frac{dQ(\cdot\mid\tau)}{d\mu}-1\right)
             \quad\text{in }L^2(\mu).
\]
Privacy in both directions and $e^\eps-1\le2\eps$ give $\|f_\tau\|\le1$.

Fix $x,i,a$ and $y=(s,t)$. Consider a user who takes action $a$ at $x$,
stops at $H-n$ and collects all rewards on the chains and at the start.
For each of the two outcomes $\sigma$, this specifies the entire trajectory
$\tau^\sigma$ without using $g$. In particular, waiting reveals only the
successive values of the counter. Write
\[
 G^a_{xi}(s,t)=\sum_{\sigma=\pm1}
       (\tfrac12+\sigma b s g_{t+i}) f_{\tau^\sigma},
 \qquad
 T_{xij}(a)=\frac1D\sum_t g_{t+j}\left(\frac12\sum_{s=\pm1}sG^a_{xi}(s,t)\right).
\]
Here $(s,t)$ is given, so the probability in \eqref{kernel} does not
enter the average. For each $t$ the expression in parentheses is a
function of $g_{t+i}$ alone, of norm at most one. Reversing $g_{t+i}$
changes $G^a_{xi}(s,t)$ by $\pm 2b(f_{\tau^+}-f_{\tau^-})$, of norm at most $4b$. The same bound
holds after averaging over $s$.
Lemma~\ref{shift} thus gives
\begin{equation}\label{projection}
 \E_g\|T_{xij}(a)\|^2\le D^{-1}+4b^2\ind\{i=j\}.
\end{equation}

The action at $x$ can depend on the messages from earlier episodes.
Summing over both actions, put $B_{xj}=\av_i\sum_{a=\pm1}\|T_{xij}(a)\|$.
The triangle inequality in $L^2$ over $g$ gives
\[
 (\E_g B_{xj}^2)^{1/2}
 \le\av_i\sum_{a=\pm1}(\E_g\|T_{xij}(a)\|^2)^{1/2}
 \le\frac2{\sqrt D}+\frac{4b}{m}=\frac3{8m^2}.
\]
Only one of the $m$ arrival times has $i=j$.
By Markov's inequality we can fix one string $g$ such that
\begin{equation}\label{choice}
             L(g)\le\tfrac12,\qquad \av_{x,j} B_{xj}^2\le m^{-4}.
\end{equation}
The failure probabilities are at most $1/4$ and $9/64$, respectively.
This choice depends on $Q$ and works for every $\xi$ and every policy.

\section{Information and regret}

Each state--stage pair occurs at most once. We may therefore sample
an independent action for each entry of a Markov policy before the episode. Fix such a table $\pi$ and write $a_{xi}=\pi_{h_i}(x)$.
Let $F(\pi)$ be the fraction of the $rm$ entries for which $a_{xi}\ne\xi_{xi}$.
Given $i,x$ and $(s,t)$, let $p_{xi}(s,t)$ be the probability that the
user fails to stop at $H-n$ or misses a reward at the start or on a chain.
Set $p(\pi)=\av_{x,i,s,t}p_{xi}(s,t)$. We have
\begin{equation}\label{cost}
 \ell(\pi):=\frac{(V^*-V^\pi)(s_0)}H
 \ge \frac{b\delta}{32}F(\pi)+\frac{p(\pi)}{16H}.
\end{equation}
Indeed, $(x,i)$ is uniform and the gap at $x$ is at least $bn\delta/4$,
with $n/H>1/8$. In addition to this gap, an incorrect stopping time costs
at least $1/8$ in expectation, and each missed reward costs at least $1/8$.
Since $P_{xa}(s,t)\ge1/(4D)$, the probability of either deviation under the
actual label distribution is at least $p(\pi)/2$.

Given $i,x,s,t$, the message density relative to $\mu$ is
$1+2\eps G^\pi_{xi}(s,t)$, where $G^\pi_{xi}$ is the conditional mean of
$f_\tau$. For a fixed table this mean does not depend on $\xi$. Flipping
$\xi_{xj}$ to form $\xi^{xj}$ changes only \eqref{kernel}. Since $(x,i)$
has mass $1/(rm)$ and $\sum_{s,t}w_j(s,t)=0$, the marginal densities satisfy
\begin{equation}\label{flip}
 q_\xi-q_{\xi^{xj}}=\frac{4\eps\delta\xi_{xj}}r W_{xj},\qquad
 W_{xj}=\av_i a_{xi}\av_{s,t}w_j(s,t)G^\pi_{xi}(s,t).
\end{equation}

\begin{lemma}\label{energy}
With $g$ as in \eqref{choice}, every table $\pi$ satisfies
\[
 \av_{x,j}\|W_{xj}\|^2
        \le 2m^{-4}+12p(\pi)/m .
\]
\end{lemma}
\begin{proof}
Keep the actions $a_{xi}$ at the decision states, but have the user stop
on time and collect all rewards at the start and on the chains. Replacing
$G^\pi_{xi}$ by $G^{a_{xi}}_{xi}$ in \eqref{flip} gives
\[
 W^0_{xj}=\av_i a_{xi}T_{xij}(a_{xi}),\qquad
 \|W^0_{xj}\|\le B_{xj},\qquad
 \av_{x,j}\|W^0_{xj}\|^2\le m^{-4}.
\]
Put $\Delta_{xi}=G^\pi_{xi}-G^{a_{xi}}_{xi}$. If the user stops on
time, use the same $\sigma$ in both trajectories. They agree unless
a reward is missed. Since $\|f_\tau\|\le1$, we have
$\|\Delta_{xi}(s,t)\|\le 2p_{xi}(s,t)$.
The bound also holds for any other stopping time, since then $p_{xi}(s,t)=1$.

The functions $w_j$ have Gram matrix $(\rho_{ij})$ under uniform averaging.
By \eqref{choice} its largest eigenvalue is at most $1+L(g)\le3/2$.
Thus, for fixed $x,i$,
\[
 \sum_j\left\|\av_{s,t}w_j(s,t)\Delta_{xi}(s,t)\right\|^2
 \le\tfrac32\av_{s,t}\|\Delta_{xi}(s,t)\|^2
 \le 6\av_{s,t}p_{xi}(s,t).
\]
For the first inequality, apply the transpose of the matrix with columns
$w_j/\sqrt{2D}$ to $\Delta_{xi}/\sqrt{2D}$ at each message and integrate
against $\mu$. Jensen's inequality in $i$ and averaging over $x,j$ give
$\av_{x,j}\|W_{xj}-W^0_{xj}\|^2\le6p(\pi)/m$. Now use $\|u+v\|^2\le2\|u\|^2+2\|v\|^2$.
\end{proof}

\section{Proof of Theorem 1}

Draw the $\xi_{xj}$ independently and uniformly from $\{-1,1\}$.
Let $R,\bar F,\bar p$ be the episode averages of $\E\ell(\pi_k)$,
$\E F(\pi_k)$ and $\E p(\pi_k)$, including the average over $\xi$.
By \eqref{cost},
\begin{equation}\label{pay}
 R=\frac{\E\Reg_K}{HK}\ge\frac{b\delta}{32}\bar F+\frac{\bar p}{16H}.
\end{equation}
Write $P_\xi$ for the law of the learner's random seed, sampled tables
and messages. Let $\bar D$ be the average of
$\KL(P_\xi\Vert P_{\xi^{xj}})$ over $\xi$ and $(x,j)$. At a common history
the next table has the same law under the two models. Since
$q_{\xi^{xj}}\ge e^{-\eps}$, \eqref{flip} and $\KL\le\chi^2$ bound the
one-message divergence by $16e\eps^2\delta^2\|W_{xj}\|^2/r^2$.
Denote $W_{xj}$ in episode $k$ by $W_{kxj}$. The chain rule gives
\begin{align*}
 \bar D &\le\frac{16e\eps^2\delta^2}{r^2}
 \sum_{k=1}^K\E\left[\av_{x,j}\|W_{kxj}\|^2\right] \\
 &\lesssim\frac{K\eps^2\delta^2}{r^2}(m^{-4}+\bar p/m)
 \lesssim\frac{K\eps^2\delta^2}{r^2}(m^{-4}+R).
\end{align*}
The histories in the first line are drawn under $P_\xi$. Lemma~\ref{energy}
applies to each table the learner selects, and \eqref{pay} gives
$\bar p/m\le16HR/m\le512R$.

For a fixed pair $(x,j)$ let $f$ be the fraction of tables in the record
prescribing an action different from $\xi_{xj}$ at $(x,h_j)$. Reversing
the sign changes this fraction to $1-f$ on the same record. Thus
\[
 \E_{P_\xi} f+\E_{P_{\xi^{xj}}}(1-f)\ge 1-\TV(P_\xi,P_{\xi^{xj}}).
\]
Averaging over the equally likely signs and the pairs, and applying
Pinsker's and Jensen's inequalities, gives
$\bar F\ge(1-\sqrt{\bar D/2})/2$.

Take $\delta=\eta m^2r/(\eps\sqrt K)$ with $\eta>0$ a sufficiently small
absolute constant. The assumption on $K$ gives $\delta\le\eta m^{-3}$,
so \eqref{kernel} is valid. If $R<b\delta$, then $m^4R\le\eta/32$ and
$\bar D\lesssim\eta^2(1+m^4R)$ is at most $1/8$ for small enough $\eta$.
Hence $\bar F\ge3/8$ and \eqref{pay} gives $R\ge3b\delta/256$.
The same inequality holds when $R\ge b\delta$. Some fixed choice of
$\xi$ therefore gives expected regret at least
\[
             3HKb\delta/256\asymp Hmr\sqrt K/\eps
                            \asymp H^2S\sqrt K/\eps . \qed
\]

The choice of $g$ in \eqref{choice} uses the fact that the channel is
fixed in advance. The same lower bound holds if a sequence $(Q_k)$ is
drawn before play, independently of the process, with each $Q_k$
$\eps$-private conditional on this draw. Indeed, write $B_{xj}(Q_k,g)$
for the bound in episode $k$. The same argument gives a single $g$ with
$L(g)\le1/2$ and $\av_{k,x,j}\E_{Q_{1:K}} B_{xj}(Q_k,g)^2\le m^{-4}$.
Include the draw in the learner's seed and average the two bounds for
$W^0$ and $W-W^0$ over the draw and the episodes.

\section*{Acknowledgements}
Generative AI tools were used to assist with literature searches, manuscript
preparation, mathematical derivations, and numerical code development.


{\small
\begin{thebibliography}{9}\setlength{\itemsep}{2pt}\setlength{\parskip}{0pt}
\raggedright
\bibitem{ACT}
J. Acharya, C. L. Canonne and H. Tyagi.
\href{https://proceedings.mlr.press/v99/acharya19a.html}{Inference under information constraints: Lower bounds from chi-square contraction}. COLT, 2019.
\bibitem{Domingues}
O. Darwiche Domingues, P. M\'enard, E. Kaufmann and M. Valko.
\href{https://proceedings.mlr.press/v132/domingues21a.html}{Episodic reinforcement learning in finite MDPs: Minimax lower bounds revisited}. ALT, 2021.
\bibitem{Garcelon}
E. Garcelon, V. Perchet, C. Pike-Burke and M. Pirotta.
Local differential privacy for regret minimization in reinforcement learning.
\arx{2010.07778}, 2021 revision.
\bibitem{Richard}
H. Richard. Improved regret bounds in tabular RL under local differential
privacy. \arx{2611.03026v1}, 2026.
\end{thebibliography}}
\end{document}